\documentclass[journal]{IEEEtran}
\usepackage{amsmath,amsfonts}
\usepackage{algorithm}
\usepackage{algpseudocode}
\usepackage{array}
\usepackage[caption=false,font=normalsize,labelfont=sf,textfont=sf]{subfig}

\usepackage{textcomp}
\usepackage{stfloats}
\usepackage{url}
\usepackage{verbatim}
\usepackage{graphicx}
\usepackage{xcolor}
\usepackage{booktabs}
\usepackage{hyperref}
\usepackage{eso-pic}

\usepackage[
    backend=biber,
    style=ieee,
    mincitenames=1,
    maxcitenames=2,
    maxbibnames=6,
    isbn=false,
    url=false,
    natbib=true]{biblatex}
\usepackage{doi}
\usepackage[capitalise]{cleveref}
\hypersetup{colorlinks=true, unicode=true, linkcolor=[rgb]{0.10,0.05,0.67}, citecolor=[rgb]{0.10,0.05,0.67}, filecolor=[rgb]{0.10,0.05,0.67}, urlcolor=[rgb]{0.10,0.05,0.67}}
\graphicspath{{Images/}}

\newcommand{\iconcyl}{\raisebox{-0.15ex}{\includegraphics[height=1.4ex]{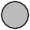}}}
\newcommand{\iconbox}{\raisebox{-0.15ex}{\includegraphics[height=1.4ex]{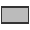}}}

\begin{document}
\title{Hybrid Reinforcement Learning and Planning for
Whole-Body Contact-Rich Manipulation}
\author{Francesco Cufino$^{1,2}$,~\IEEEmembership{}
        Marina Y. Aoyama$^{2}$,~\IEEEmembership{}
        João Moura$^{2}$,~\IEEEmembership{}
        Sethu Vijayakumar$^{2}$~\IEEEmembership{} 
\thanks{$^{1}$ The author is PRISMA Lab, department of Electrical Engineering and Information Technology of the University of Naples Federico II, Via Claudio, 21, Naples, 80125, Italy. Corresponding author e-mail:
 francesco.cufino@unina.it 
$^{2}$ The authors are with The University of Edinburgh, Edinburgh, UK  %
}%
}
\AddToShipoutPictureBG*{%
  \AtPageUpperLeft{%
    \put(0,\LenToUnit{-0.9cm}){%
      \makebox[\paperwidth][c]{%
        \parbox{0.85\paperwidth}{\centering\scriptsize
          This work has been submitted to the IEEE for possible publication.
          Copyright may be transferred without notice, after which this
          version may no longer be accessible.}}}}}
\maketitle
\thispagestyle{empty}
\pagestyle{empty}%

\begin{abstract}
Whole-body contact-rich manipulation, in which a robot interacts with an object through multiple contacts along its links, involves intermittent contacts that are difficult to reason about explicitly, making reinforcement learning (RL) a promising approach.
However, before and in-between contacts, the robot must often perform contact-free motions around the object.
Under sparse rewards, those motions are typically hard to discover, making RL training longer and less reliable.
In this work, instead of relying on dense rewards or demonstrations to guide exploration, we propose 
combining RL and motion planning.
We train the policy from a nominal configuration close to contact, which only learns the contact-rich phase, and employ an online planner for the contact-free motions.
We introduce a learned external critic to coordinate the two components.
This critic evaluates task success for each state under the policy, deciding at runtime when to transition to the planner and defining the robot's target.
We validate our framework in simulation on two whole-body planar pushing tasks, where, within the same training budget, it reaches a higher success rate than pure RL and a reset-based baseline, at a lower training cost and more reliably across training runs, and demonstrate it on a real robot.
\end{abstract}

\section{Introduction}
Robotic manipulation encompasses a broad range of interaction modes, spanning from delicate, dexterous interactions to the coarse manipulation of large or heavy objects.
Most of the literature has addressed manipulation through a dedicated end-effector, such as a gripper or a robotic hand, while extending manipulation to the arm and the rest of the body remains an open challenge~\cite{billard2019trends}. Like humans, robots can also manipulate an object with their whole body~\cite{leve2025scaling,barreiros2025learning}, establishing contact at multiple points along the links and gaining control authority over objects that a single end-effector could not handle.

The price to pay is a much harder control problem: contacts are multiple, intermittent, and governed by friction and inertial parameters that are difficult to model accurately, and model-based approaches that reason explicitly about contacts are computationally demanding~\cite{posa2014direct,pang2023global,leve2025scaling}.
Imitation learning offers an alternative~\cite{chi2025diffusion}, and has also been applied to whole-body manipulation~\cite{barreiros2025learning}; however, human demonstrations are hard to obtain in this setting, since teleoperating contacts along the whole kinematic chain is considerably more difficult than guiding an end-effector.
Reinforcement learning (RL) is a natural answer to these difficulties, since it acquires interaction strategies directly from experience~\cite{andrychowicz2020learning,delaguila2023nonprehensile,barreiros2025learning}, but it pays for this with a long and difficult exploration.

\begin{figure*}[!t]
    \centering
    \captionsetup[subfloat]{font=footnotesize, labelfont=footnotesize}
    \subfloat[Cylinder][\iconcyl\ Cylinder]{%
        \includegraphics[width=0.49\textwidth, trim={0 0.1cm 0 0}, clip]{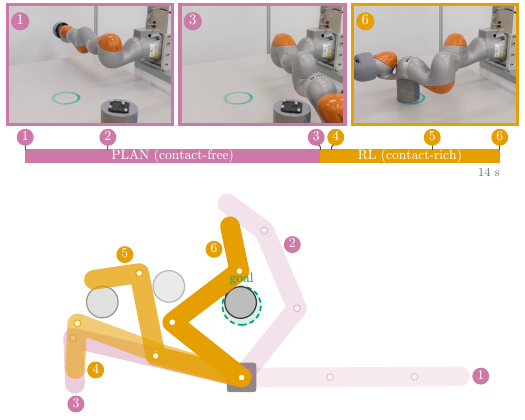}\label{fig:teaser_cyl}}\hfill
    \subfloat[Box][\iconbox\ Box]{%
        \includegraphics[width=0.49\textwidth, trim={0 0.1cm 0 0}, clip]{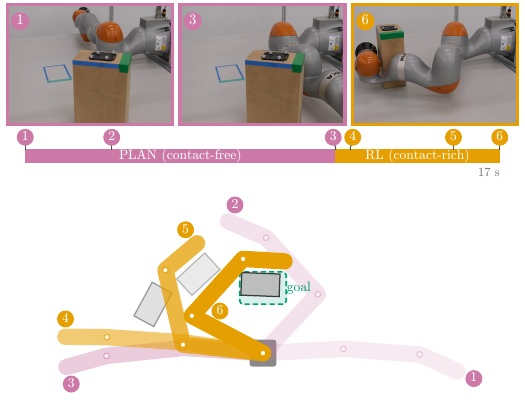}\label{fig:teaser_box}}
    \caption{Overview of the framework in action with the arm at six instants (numbered, fainter in \texttt{PLAN}) and the goal region including its tolerance. The planner first moves the arm around the object without touching it (\texttt{PLAN}, contact-free), then the policy pushes the object to the goal (\texttt{RL}, contact-rich).}
    \label{fig:teaser}
\end{figure*}

In this work, we combine RL and motion planning so that the RL agent only learns the contact-rich part of a whole-body manipulation task, while the contact-free motions needed to reach it are delegated to a planner. A learned external critic arbitrates the two at runtime, deciding when the robot should be repositioned and where (Fig.~\ref{fig:teaser}).


\subsection{Challenges and objective}

The difficulty of whole-body manipulation is not evenly distributed. The contact-free part is a geometric problem with known dynamics and observable obstacles, which motion planning solves reliably. The contact-rich part, instead, is a hybrid problem: reasoning jointly over contact modes and the motion of robot and object is combinatorial and hard to scale for model-based methods~\cite{posa2014direct,hauser2011randomized,pang2023global}. Learning is worth its cost only for the contact-rich part, but a pure RL approach for the complete task ignores this asymmetry. Indeed, pure RL exploration must also cover the long contact-free motions, through the narrow free space around the object, that bring the robot to a configuration from which the contact-rich manipulation can succeed (Fig.~\ref{fig:teaser}). Under a sparse reward, random exploration rarely discovers such motions, so training becomes longer and may fail in some runs. Dense rewards~\cite{tang2023industreal}, demonstrations~\cite{bauza2025demostart,barreiros2025learning}, or reset distributions~\cite{yin2026omnireset} can guide this exploration, but require a design effort for every new task and may bias the contact behaviour the agent is meant to discover.


Our objective is to make the training of whole-body manipulation policies faster and more reliable. We achieve it by removing, rather than guiding, the exploration of contact-free motions, with a minimal design of the learning problem: a single nominal initial configuration, without dense rewards, demonstrations or engineered reset distributions.

\subsection{Methodology}
We train the RL policy from a nominal initial configuration close to contact, so that its experience is almost entirely contact-rich and the reward can remain sparse, granted only on task completion. Throughout the paper, we refer to the part of the task executed by the policy as the \emph{contact-rich phase}, which also includes the short local approach that precedes the first contact. 
At \emph{runtime}, i.e., when deploying the trained policy, the robot can start from any configuration, and the online motion planner commands the robot to a favorable configuration for the policy to achieve task success.

Making the policy and the planner work together requires deciding which of the two should be in control, and where the planner should move the robot. Both decisions are delegated to an \emph{external critic}, learned from rollouts of the policy, which scores each state by how conducive it is to task success under the policy. When the score of the current state falls below a threshold, the critic is queried over a set of candidate configurations, and the best-scoring one becomes the goal of the planner; once it is reached, control returns to the policy. Policy and planner thus alternate during the task. 

This approach learns whole-body manipulation from sparse rewards with minimal design of the learning problem, leaving contact-free motions to the planner at runtime. We validate it on two whole-body planar object pushing tasks, where the free space around the object is narrow and repositioning is correspondingly hard.



\subsection{Contributions}
\begin{itemize}
    \item We develop an algorithm for whole-body manipulation that combines an RL contact-rich policy with a contact-free motion planner at runtime,
    reducing training cost and time, and making it more reliable across training runs;
    \item We introduce an external critic, a core module, which scores how conducive a state is to task success, decides when to switch between planner and RL, and selects the robot's repositioning configuration; 
    \item We provide a procedure to tune the external critic's switching threshold based on Receiver Operating Characteristic (ROC) and Youden's J statistic~\cite{peterson1954theory, youden1950index};
    \item We experimentally evaluate our framework on simulation and on a real robot.
\end{itemize}





\section{Related Works}
\label{sec:related_works}
The literature on whole-body contact-rich manipulation covers 
model-based planning~\cite{posa2014direct,pang2023global,leve2025scaling}, learning-based methods~\cite{delaguila2023nonprehensile,barreiros2025learning}, and, more recently, hybrid approaches that combine the two~\cite{yamada2021mopa,zhou2025spire}. We review each direction and position our framework at the intersection of learned contact-rich policies and contact-free motion planning.
\subsection{Contact-rich Manipulation Planning}
Planning for contact-rich manipulation requires reasoning over both the combinatorial space of contact modes and the continuous space of robot and object motions.
\citet{posa2014direct} introduced contact-implicit trajectory optimization, embedding complementarity constraints in a nonlinear program so that contact forces emerge from the optimization itself.
Subsequent work has improved the scalability of this paradigm: \citet{pang2023global} combined a quasi-dynamic contact model with a locally smoothed approximation, enabling the use of gradient-based trajectory optimization for multi-contact manipulation tasks.
\citet{suh2026contact} introduced the Contact Trust Region for model-predictive control, enabling real-time synthesis of local contact-rich plans and their composition into global manipulation strategies, with hardware validation on a planar manipulator and a dexterous hand.
Levé~et~al. \cite{leve2024explicit,leve2025scaling} formulated whole-body contact-rich manipulation introducing a continuous surface representation and contact optimization formulation that can efficiently discover contacts anywhere on the robot body, improving computational efficiency.
On the sampling side, \citet{hauser2011randomized} proposed multi-modal RRT for humanoid manipulation, planning over discrete contact mode switches with asymptotic completeness guarantees.

While these methods produce high-quality plans, they require explicit contact models, assume known physical parameters, and the optimization-based ones are computationally demanding, 
which limits their applicability to real-time deployment under uncertainty.
Our framework sidesteps explicit contact modeling by delegating the contact-rich phase to a learned policy and restricting the planner to contact-free repositioning, where classical methods are fast and reliable.
\subsection{Reinforcement learning for contact-rich manipulation}
Reinforcement learning (RL) can acquire contact-rich skills without explicit contact models, learning directly from interaction in simulation.
\citet{delaguila2023nonprehensile} proposed a multimodal exploration strategy based on categorical distributions for planar pushing, training RL policies that handle arbitrary object starting and target poses.
For industrial assembly, \citet{tang2023industreal} demonstrated high-fidelity sim-to-real transfer of contact-rich insertion policies using signed-distance-field rewards and action integrators.
\citet{yin2026omnireset} introduced OmniReset, a framework that generates diverse simulator resets covering reaching, near-object, grasping, and near-goal states, enabling on-policy RL to solve long-horizon dexterous tasks.
In the context of whole-body manipulation, \citet{barreiros2025learning} combined example-guided RL with a soft-skinned humanoid, learning robust pivoting and lifting behaviors from a single demonstration.

These methods show that RL can learn contact behaviors, but each requires substantial task-specific engineering---whether through dense reward shaping~\cite{tang2023industreal}, carefully designed reset distributions~\cite{yin2026omnireset}, or demonstrations~\cite{barreiros2025learning}.
Without such guidance, RL requires extensive exploration, especially in whole-body tasks, where the robot must also learn contact-free repositioning.
In our framework for whole-body manipulation, the only task-specific input to the RL agent is a single nominal initial configuration, without requiring demonstrations, shaped rewards, or engineered reset distributions.
%
%
%
\subsection{Combining learned policies with motion planning}
A growing body of work decomposes manipulation into phases handled by different modules.
\citet{yamada2021mopa} augmented the RL action space with motion planner calls, allowing the agent to invoke contact-free planning for large joint displacements while retaining direct control for contact-rich manipulation.
\citet{zhou2025spire} used task and motion planning to decompose long-horizon tasks into sub-problems, training imitation and RL policies for the contact-rich segments while the planner handles transitions.
\citet{barreiros2025learning} also use motion planning to bootstrap RL.
In these approaches, the planner either operates within the RL loop~\cite{yamada2021mopa}, provides demonstrations for training~\cite{barreiros2025learning}, or defines sub-task boundaries offline~\cite{zhou2025spire}. Skill chaining~\cite{konidaris2009skill,bagaria2019option}, instead, learns by RL a chain of skills, each bringing the system to the states from which the next one succeeds.

Our framework differs in that we train the RL policy independently of the planner and combine them only at runtime through a learned external critic, which decides whether to let the policy act or invoke the planner to reposition the robot. The planner thus takes the role of the skills that reach contact, whose exploration is removed from training.
This requires no decomposition of the task into predefined sub-problems, and keeps the planner out of the training loop, which matters for our goal of reducing training time. Placing the planner in the loop would instead make it the bottleneck of training: whole-body RL relies on massively parallel GPU simulation, and the planner could be queried at every training step, in each of thousands of environments.


\section{Method}
\begin{figure}[t]
    \centering
    \includegraphics[width=\columnwidth]{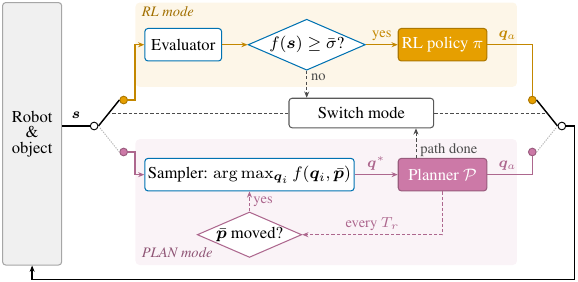}
    \caption{Runtime overview. In \texttt{RL} mode, the evaluator scores every state; below $\bar{\sigma}$, the mode switches to \texttt{PLAN}, where the sampler selects $\boldsymbol{q}^*$ and the planner moves the robot there; once the path is completed, the mode returns to \texttt{RL} and the LSTM state of $\pi$ is reset (Alg.~\ref{alg:pipeline}). Each mode switch sets both switches to the terminals of its colour. Blue: external critic; dashed lines: events and switch commands.}
    \label{fig:method}
\end{figure}

The proposed framework consists of three components. An \emph{RL agent} (Sec.~\ref{sec:rl_agent}) is trained to solve the contact-rich phase of the task from a nominal initial configuration within contact range of the object. An \emph{external critic} (Sec.~\ref{sec:external_critic}) evaluates the current state at runtime and decides whether to let the RL agent act or to switch control to a contact-free \emph{online motion planner} (Sec.~\ref{sec:online_motion_planner}). The three operate together at runtime, as described in Sec.~\ref{sec:algorithm_pipeline} and summarized in Fig.~\ref{fig:method}.

%
\subsection{RL Agent}
\label{sec:rl_agent}
We consider a contact-rich whole-body manipulation task formulated as a Markov Decision Process (MDP) $\mathcal{M} = (\mathcal{S}, \mathcal{A}, P, r, \gamma)$ with discount factor $\gamma \in (0,1]$. The state $\boldsymbol{s} = (\boldsymbol{q}, \boldsymbol{p}) \in \mathcal{S} = \mathcal{Q} \times \mathcal{X}$ comprises the robot joint configuration $\boldsymbol{q} \in \mathcal{Q} \subseteq \mathbb{R}^n$ and the object pose $\boldsymbol{p} \in \mathcal{X} \subseteq SE(2)$, where $n \in \mathbb{N}$ is the number of actuated joints. The action $\boldsymbol{a} \in \mathcal{A} \subseteq \mathbb{R}^n$ consists of continuous joint-level velocity commands, and $P(\boldsymbol{s}' \mid \boldsymbol{s}, \boldsymbol{a})$ models the transition dynamics. We consider a sparse reward $r(\boldsymbol{s}) \in \{0, k\}$, where $k > 0$ is assigned upon task completion. The objective is to learn a policy $\pi(\boldsymbol{a} \mid \boldsymbol{s})$ maximizing:
\begin{equation}
J(\pi) = \mathbb{E}_{\pi} \left[\sum_{t=0}^{H} 
\gamma^t r(\boldsymbol{s}_t)\right].
\end{equation}
This problem is challenging due to 
(i) sparse reward signals, 
(ii) its long-horizon nature, and 
(iii) the need to explore, through contact-free motions, a narrow subset of the state space.

First, to keep the sparse reward sufficient~(i), we define a single nominal robot configuration $\boldsymbol{q}_0 \in \mathcal{Q}$, while the object pose is sampled uniformly within a predefined region.
The configuration $\boldsymbol{q}_0$ places the robot close to the object, in a posture from which a short local motion brings it into contact, and the resulting contact makes the task progress towards the goal.
The policy thus experiences the contact-rich phase from the very first episodes, reaching the sparse reward by exploration.
\cref{sec:implementation_details} details the choice of $\boldsymbol{q}_0$, the only task-specific input to the learning algorithm.
Furthermore, to deal with long horizon nature~(ii), we adopt a recurrent policy architecture, because whole-body manipulation involves extended sequences of contacts whose outcome depends on the interaction history. We use Proximal Policy Optimization (PPO)~\cite{schulman2017proximal} with recurrent neural networks (PPO-RNN), where both the policy and value networks use a Long Short-Term Memory (LSTM)~\cite{hochreiter1997long}. 
%
Finally, to deal with the difficulty of exploring a narrow subset~(iii), we remove this part from the training and delegate it to the other modules of the framework.
%
%

%
%
\subsection{External critic}
\label{sec:external_critic}
 
The external critic is the key component that coordinates the RL policy with the online motion planner. It comprises two submodules: an \emph{evaluator} and a \emph{sampler}. At each state, the evaluator predicts a score indicating how conducive that state is to task success under the policy. When the score falls below a threshold, the sampler selects robot joint positions $\boldsymbol{q}^* \in \mathcal{Q}$ with a higher predicted score and provides them as a goal to the online motion planner, which moves the robot towards a configuration from which the policy can complete the task.
 
The evaluator is a neural network $f: \boldsymbol{s} \in \mathcal{S} \mapsto \sigma \in [0, 1]$ that maps a state $\boldsymbol{s}$ to a score $\sigma$ indicating how conducive that state is to successful task completion.
It is trained offline, after the RL agent training is complete, on rollouts of the trained RL policy.
The object pose is sampled in the same region as in the policy training, while the robot starts from two sets of initial configurations. In $20\,\%$ of the episodes, the robot starts from the nominal configuration $\boldsymbol{q}_0$ perturbed with zero-mean Gaussian noise of standard deviation $\delta_q$, resampled until collision-free; in the remaining $80\,\%$, it starts from an arbitrary collision-free configuration within the joint limits. The second set covers the configurations that the sampler queries at runtime; the first keeps the data dense around $\boldsymbol{q}_0$, where good repositioning targets lie and which a uniform distribution would barely cover. The proportion is a heuristic choice: the arbitrary set must cover the whole collision-free space, whereas a small fraction suffices for the comparatively small neighbourhood of $\boldsymbol{q}_0$.
From each episode we keep the initial state and up to $20$ states sampled uniformly along the episode, since consecutive states are nearly identical. Each kept state $\boldsymbol{s}_t$ is labeled as
\begin{equation}
    y_t = \begin{cases}
        \gamma^{T-t-1}_e, & \text{if the episode succeeds,} \\
        0, & \text{otherwise,}
    \end{cases}
\end{equation}
where $\gamma_e \in (0, 1] \subset \mathbb{R}$ is a discount factor for the evaluator labels, $T$ is the episode length, and $t$ is the current time step. States visited early in successful episodes receive scores close to $\gamma_e^T$, while states closer to task completion receive scores approaching $1$. States from failed episodes receive a score of $0$. The evaluator is a multilayer perceptron (MLP), which depends on the current state only, trained via supervised learning to regress these labels.

The other submodule of the external critic, the sampler, at runtime selects the best joint configuration from a candidate set $\mathcal{Q}(\boldsymbol{p}) = \{\boldsymbol{q}_i\}_{i=1}^{M} \subseteq \mathcal{C}_{\text{free}}(\boldsymbol{p})$, with $\mathcal{C}_{\text{free}}(\boldsymbol{p}) \subseteq \mathcal{Q}$ denoting the set of collision-free joint configurations given the object pose $\boldsymbol{p}$.  
The candidates are drawn from a predefined grid or sampled randomly within the joint limits, retaining only collision-free configurations. Since the free space around the object may split into disconnected regions, only the candidates in the connected component of $\mathcal{C}_{\text{free}}(\boldsymbol{p})$ that contains the current configuration are kept, so that every candidate is reachable by the planner. For each candidate $\boldsymbol{q}_i$, the evaluator is queried on the state $\boldsymbol{s}_i =(\boldsymbol{q}_i, \bar{\boldsymbol{p}})$, where $\bar{\boldsymbol{p}}$ is the current observed object pose. The sampler returns the candidate with the highest score
\begin{equation}
    \boldsymbol{q}^* = \arg\max_{\boldsymbol{q}_i \in \mathcal{Q}(\bar{\boldsymbol{p}})} f(\boldsymbol{q}_i, \bar{\boldsymbol{p}}).
    \label{eq:sampler}
\end{equation}
This configuration $\boldsymbol{q}^*$ is then provided as the goal to the online motion planner.

%
%
%
\subsection{Online motion planner}
\label{sec:online_motion_planner}
The online motion planner $\mathcal{P}$ generates a contact-free path in joint space from the current configuration $\boldsymbol{q}$ to the target $\boldsymbol{q}^*$ selected by the external critic, avoiding collision with the object. A path follower then tracks this path under specified velocity and acceleration profiles, outputting at each control step a joint position command $\boldsymbol{q}_a \in \mathbb{R}^n$. We denote these two operations as $\mathcal{P}.\text{plan}(\boldsymbol{s}, \boldsymbol{q}^*)$ for computing the path and $\mathcal{P}.\text{step}()$ for querying the next waypoint along it (see Alg.~\ref{alg:pipeline}).
The framework is independent of the chosen planner; our experiments use a grid-based planner, based on weighted A$^*$~\cite{Pohl1969}, described in Sec.~\ref{sec:implementation_details}.
%
%
\subsection{Algorithm pipeline}
\label{sec:algorithm_pipeline}

\begingroup
\makeatletter
\def\fs@ruled{\def\@fs@cfont{\bfseries}\let\@fs@capt\floatc@ruled
  \def\@fs@pre{\kern7pt\hrule height.8pt depth0pt \kern2pt}%
  \def\@fs@post{\kern2pt\hrule\relax}%
  \def\@fs@mid{\kern2pt\hrule\kern2pt}%
  \let\@fs@iftopcapt\iftrue}
\makeatother
\begin{algorithm}[t]
\caption{Runtime algorithm pipeline}\label{alg:pipeline}
\footnotesize
\begin{algorithmic}[1]
\Require policy $\pi$, evaluator $f$, planner $\mathcal{P}$, threshold $\bar{\sigma}$, planning check period $T_r$
\State $\texttt{mode} \gets \texttt{RL}$
\While{task not completed}
    \State Observe $\boldsymbol{s} = (\bar{\boldsymbol{q}}, \bar{\boldsymbol{p}})$
    \If{$\texttt{mode} = \texttt{RL}$}
        \If{$f(\boldsymbol{s}) < \bar{\sigma}$}
            \State Discard any previous path;\ $\texttt{mode} \gets \texttt{PLAN}$
        \Else
            \State $\boldsymbol{q}_a \gets \text{integrate}(\pi(\boldsymbol{s}))$;\ command $\boldsymbol{q}_a$
        \EndIf
    \EndIf
    \If{$\texttt{mode} = \texttt{PLAN}$}
        \If{just switched \textbf{or} $T_r$ elapsed since the last check}
            \If{no path available \textbf{or} object moved since the last plan}
                \State $\boldsymbol{q}^* \gets$ sampler, Eq.~\eqref{eq:sampler}
                \If{$f(\boldsymbol{q}^*, \bar{\boldsymbol{p}}) \geq \bar{\sigma}$}
                    \State $\mathcal{P}.\text{plan}(\boldsymbol{s}, \boldsymbol{q}^*)$
                \EndIf
            \ElsIf{path completed}
                \State Reset the internal states of $\pi$;\ $\texttt{mode} \gets \texttt{RL}$
            \EndIf
        \EndIf
        \State $\boldsymbol{q}_a \gets \mathcal{P}.\text{step}()$;\ command $\boldsymbol{q}_a$
    \EndIf
\EndWhile
\end{algorithmic}
\end{algorithm}
\endgroup

\cref{alg:pipeline} describes the runtime logic that combines the previously explained components.
The external critic switches between two modes, \texttt{RL} and \texttt{PLAN}.
Both modes operate within the same loop, working at a control period $\Delta t \in \mathbb{R}$.

In \texttt{RL} mode, at each control step, the evaluator scores the current state.
While the score exceeds the threshold~$\bar{\sigma} \in (0, 1)$, the robot commands the joint position integrated from the policy's joint velocity.
If the score $\sigma$ drops below $\bar{\sigma}$, the robot switches to \texttt{PLAN} mode.


In \texttt{PLAN} mode, the robot follows at each control step the path towards the configuration $\boldsymbol{q}^*$ selected by the sampler, while the planning logic runs with period $T_r$. The planner computes a path upon entering \texttt{PLAN} mode, and recomputes it only if no valid one exists or the object has moved beyond a small tolerance (Table~\ref{tab:exp_params}), e.g., because of a disturbance. The best candidate becomes the new goal only if its score is at least $\bar{\sigma}$ and the planner finds a path to it; otherwise, the robot keeps the current motion until the next check. Once the robot completes the path with the object still, the LSTM hidden states of the policy are reset, since the previous history is no longer relevant, and the algorithm returns to \texttt{RL} mode.

\subsection{Algorithm tuning}
\label{sec:algorithm_tuning}
The algorithm in Sec.~\ref{sec:algorithm_pipeline} crucially depends on the score threshold $\bar{\sigma}$, which determines the switching between the RL policy and the planner: setting it too high causes unnecessary replanning; setting it too low allows the policy to act from states where it is likely to fail.

We select $\bar{\sigma}$ using Youden's J statistic~\cite{youden1950index}, a standard method for determining optimal decision thresholds in binary classification. The procedure is as follows. We split the RL rollout data collected for training the evaluator (Sec.~\ref{sec:external_critic}) into a training set (80\%) and a held-out set (20\%).
The evaluator is trained on the training set only. After the evaluator has been trained, for each state in the held-out set, we record the evaluator score $\sigma$ and a binary label indicating whether the corresponding episode ended in success or failure. Finally, we consider as candidates threshold $\bar{\sigma}$ each unique score value observed in the held-out set. For each of them, we compute the True Positive Rate (TPR) --- the fraction of states from successful episodes with $\sigma \geq \bar{\sigma}$ --- and the False Positive Rate (FPR) --- the fraction of states from failed episodes with $\sigma \geq \bar{\sigma}$, as $\sigma$ varies. The optimal threshold is selected as
\begin{equation}
    \bar{\sigma} = \arg\max_{\sigma} \; J(\sigma), \quad J(\sigma) = \text{TPR}(\sigma) - \text{FPR}(\sigma).
\end{equation}
This formulation identifies the threshold that best separates states leading to task success from those leading to failure. The threshold is thus specific to the evaluator, and hence to the policy whose rollouts it is trained on.
The quality of this separation is assessed through the Receiver Operating Characteristic (ROC) curve~\cite{peterson1954theory}, which plots TPR against FPR for all thresholds. The area under the ROC curve (AUC) measures the overall discriminative ability of the evaluator: it equals $1$ for a perfect separation and $0.5$ for a random one. Section~\ref{sec:ablation_value} reports both, also for an alternative scoring model.

\section{Evaluation}
We evaluate the framework on two robotic planar whole-body pushing tasks, in which a robot contacts an object with its entire kinematic chain. 
%
%
\subsection{Task description}
\label{sec:task_description}
We consider a planar whole-body pushing task in which a 7-DOF Kuka LBR iiwa 14 manipulator has to push an object toward a goal pose. The robot is mounted with its base tilted 90° around the y-axis of the base link frame; three joints (2, 4, and 6) are actuated while the remaining are locked, confining the motion to a plane.
We evaluate the framework on two task variants: (i)~repositioning a cylindrical object, where the goal specifies only a target position, and (ii)~repositioning and reorienting a cuboid object, where the goal specifies both position and orientation. 
Task~(i) succeeds when the Euclidean distance between the object and the goal positions is below $0.02$\,m. Task~(ii), instead, bounds the infinity norm of the position error by the same $0.02$\,m, to account for the additional orientation requirement, and also requires the yaw error to be below $0.1$\,rad.
The task fails upon workspace violation, joint limit violation, prolonged object rest outside the goal region, or timeout. In both variants, the object starts with a position and orientation specified in a range and the robot starts from an arbitrary collision-free configuration within joint limits. The robot must first reposition itself in a configuration from which the contact-rich manipulation can succeed. Fig.~\ref{fig:teaser} illustrates this two-phase behavior on the real robot.

\subsection{Implementation details}
\label{sec:implementation_details}

The policy and value networks are [256]--LSTM(256)--[128], the MLP value network of the ablation (Sec.~\ref{sec:ablation_value}) is [256, 128], and the evaluator is [64, 64, 256, 128], with ELU hidden activations; the outputs are tanh for the policy, linear for the value networks, and sigmoid for the evaluator.
\cref{tab:exp_params} in Appendix~\ref{app:params} reports the remaining hyper-parameters.
Below we detail task-specific choices.

\paragraph{RL agent}
The policy is trained in simulation using Isaac Lab~\cite{mittal2025isaac} with parallel environments, with the observation state, action, and reward formulations introduced in Sec.~\ref{sec:rl_agent}. It is trained with three seeds per task, i.e., three independent training runs. For the cylinder variant, the object orientation is omitted from the state.
In both variants, $\boldsymbol{q}_0$ is chosen arbitrarily among the configurations in which, for every object position $\boldsymbol{p}_o \in \mathbb{R}^2$ in the evaluation region, the link closest to the object is within $d_{\max}$ of its surface and its distal endpoint $\boldsymbol{e}_d$, i.e., the one farther from the base, lies behind the object with respect to the goal $\boldsymbol{p}_g$:
\begin{equation}
(\boldsymbol{p}_o - \boldsymbol{e}_d)^\top (\boldsymbol{p}_g - \boldsymbol{p}_o) > 0.
\label{eq:nominal_criterion}
\end{equation}
The arm thus lies alongside the object, so that a rotation of the kinematic chain pushes it towards the goal. The object initial pose is sampled uniformly in a region containing the evaluation region (Table~\ref{tab:exp_params}). Throughout the paper, a \emph{training step} denotes one control step of all the parallel environments.

\paragraph{External critic}
The evaluator is trained separately for each task and training run, and its threshold is selected on the rollouts of each run, using the same procedure. The threshold is thus the only parameter that differs between runs (Sec.~\ref{sec:algorithm_tuning}); its values are reported in Table~\ref{tab:exp_params}. Data are collected with the same episode and object rest timeouts used for evaluation.

\paragraph{Online planner}
The active joint space is discretized into a uniform grid; a collision map is computed via forward kinematics, approximating links as capsules and the object as a cylinder or an oriented box, according to the task variant, inflated by a safety margin. Collision-free paths are found with bidirectional weighted A$^*$~\cite{Pohl1969}, smoothed with cubic B-splines, and tracked by a trapezoidal velocity profile follower. This implementation suits our planar setting but can be replaced by any collision-free motion planner.

\subsection{Simulation results}
\begin{figure}[t]
    \centering
    \includegraphics[width=\columnwidth]{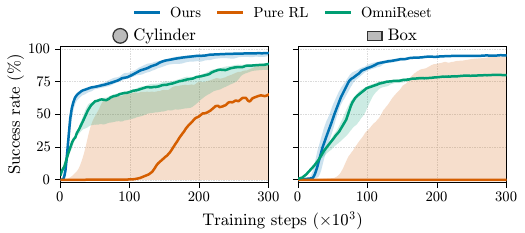}
    \caption{Training curves of the RL policy of each method, on its own training initial conditions, smoothed with a moving average over $10$ logged points. Lines: median over three seeds; shaded areas: range [min, max].}
    \label{fig:training_curves}
\end{figure}

All RL policies are trained with the same budget of $3 \cdot 10^5$ training steps and three seeds per method and task, which takes between $17$\,h and $24$\,h per run on a single NVIDIA GeForce RTX 5090 GPU, depending on the method, the task and the seed. We report the median and the range [min, max] over the seeds, which with three seeds are the values of all the runs. Since pure RL does not converge in some runs, we also compare the methods by the number of runs that reach a given success rate within the budget. Fig.~\ref{fig:training_curves} reports the training curves of our RL agent and of the baselines for both task variants, and Table~\ref{tab:training_cost} the corresponding training cost, including, for our framework, the collection of the rollouts and the training of the evaluator. In both, the success rate (SR) refers to the RL policy alone, on the initial conditions it is trained on; the SR at budget is averaged over the last $5\,\%$ of training.
The success rate of the full pipeline is evaluated on $4096$ episodes ($256$ parallel environments, $16$ episodes each) from random collision-free robot configurations. During this evaluation, the episode timeout and the object rest timeout are extended to $30$\,s and $15$\,s, since the object is intentionally still while the planner repositions the robot.

\begin{table}[t]
    \centering
    \caption{Training costs within the training budget ($3 \cdot 10^5$ steps), median [min, max] over three runs. ($1/3$): only run that reached it; --: not reached.}
    \label{tab:training_cost}
    \footnotesize
    \setlength{\tabcolsep}{3pt}
    \begin{tabular}{@{}lcccc@{}}
        \toprule
        & \multicolumn{2}{c}{Steps to SR ($10^{3}$)} & Time to & SR at \\
        \cmidrule(lr){2-3}
        Method & $80\,\%$ & $90\,\%$ & $90\,\%$ (h) & budget (\%) \\
        \midrule
        \multicolumn{5}{@{}l}{\iconcyl\ \textit{Cylinder}} \\
        Ours      & 103\,{\scriptsize[91, 114]} & 145\,{\scriptsize[137, 186]} & 9.48\,{\scriptsize[9.15, 11.81]} & 96.9\,{\scriptsize[94.3, 97.3]} \\
        Pure RL   & 244 ($1/3$) & -- & -- & 64.7\,{\scriptsize[0.0, 88.9]} \\
        OmniReset & 207\,{\scriptsize[200, 261]} & -- & -- & 88.2\,{\scriptsize[84.1, 88.9]} \\
        \midrule
        \multicolumn{5}{@{}l}{\iconbox\ \textit{Box}} \\
        Ours      & 85\,{\scriptsize[75, 93]} & 125\,{\scriptsize[112, 140]} & 9.08\,{\scriptsize[7.39, 9.11]} & 95.3\,{\scriptsize[95.1, 95.3]} \\
        Pure RL   & 164 ($1/3$) & 209 ($1/3$) & 13.74 ($1/3$) & 0.0\,{\scriptsize[0.0, 94.4]} \\
        OmniReset & 247\,{\scriptsize[224, 275]} & -- & -- & 80.3\,{\scriptsize[80.2, 80.4]} \\
        \bottomrule
    \end{tabular}
\end{table}

\subsection{Baselines comparison}
\label{sec:baselines}
We compare our framework with two baselines, pure RL and OmniReset~\cite{yin2026omnireset}, on training cost, i.e., the training steps and wall-clock time needed to reach a given success rate on the initial conditions each method is trained on. This is the natural measure of learning progress, since the policies are trained for different roles: ours only for the contact-rich phase from $\boldsymbol{q}_0$, the baselines for the whole task. The whole task, which starts from arbitrary collision-free configurations (Sec.~\ref{sec:task_description}), is solved by our framework through the full pipeline, which succeeds in $94.9\,\%$ [$94.0$, $96.8$] and $94.1\,\%$ [$91.4$, $94.5$] of the episodes on the cylinder and the box, respectively. The rollouts and the training of the evaluator take a median of $0.39$\,h [$0.27$, $0.45$] on the cylinder and $0.28$\,h [$0.28$, $0.35$] on the box, about $4\,\%$ of the total time our framework needs to reach $90\,\%$ (at most $4.3\,\%$ across the runs).

The first baseline is pure RL with sparse rewards, trained from random collision-free configurations, with the object in the evaluation region; the RL agent must thus solve the entire task, including the contact-free repositioning. 
As shown in Fig.~\ref{fig:training_curves} and Table~\ref{tab:training_cost}, our framework reaches $90\,\%$ in all runs, after a median of $145 \cdot 10^3$ training steps ($9.48$\,h) on the cylinder and $125 \cdot 10^3$ ($9.08$\,h) on the box. Pure RL, instead, is both less reliable and slower: within the budget, it reaches $80\,\%$ in only one of the three runs on each object ($2.4\times$ and $1.9\times$ the training steps of the median run of our framework), and $90\,\%$ in a single run, on the box ($1.7\times$ the training steps and $1.5\times$ the time); the other runs end at $0\,\%$ or plateau below $90\,\%$. Removing contact-free exploration from training thus reduces both its cost and its dependence on the training run.

The second baseline is OmniReset, whose training episodes start, in equal proportions, from random collision-free configurations, near the object, or near the goal. The last two groups use configurations that satisfy the criterion of Eq.~\eqref{eq:nominal_criterion}, so that two thirds of the episodes start from configurations of the same kind as $\boldsymbol{q}_0$. 
OmniReset reaches $80\,\%$ in all runs, after a median of $207 \cdot 10^3$ training steps on the cylinder and $247 \cdot 10^3$ on the box, $2.0\times$ and $2.9\times$ more than our framework, but reaches $90\,\%$ in none, ending at a median of $88.2\,\%$ [$84.1$, $88.9$] and $80.3\,\%$ [$80.2$, $80.4$].
Moreover, it requires designing a task-dependent reset distribution spanning several stages of the interaction, whereas our framework only requires a single nominal configuration.

MoPA-RL~\cite{yamada2021mopa}, the closest prior work, is not included as a baseline: it calls the planner from the RL action space, which is impractical with thousands of GPU-parallel environments (Sec.~\ref{sec:related_works}), and adapting it to our setting would require changing its integration strategy, which is precisely what distinguishes it from our framework.

In summary, only our framework reaches $90\,\%$ in all runs. No baseline reaches it on the cylinder, and the only baseline run reaching it on the box takes $1.5\times$ the training time of ours.



\subsection{Ablation: evaluator vs value function}
\label{sec:ablation_value}
A natural alternative to the evaluator in the external critic is the value function $V: \boldsymbol{s} \in \mathcal{S} \mapsto v \in \mathbb{R}$ from PPO, since it is already available from training. The value $v$ can be used in place of the score $\sigma$ in our algorithm. However, the sampler queries the score pointwise on arbitrary candidate states (Sec.~\ref{sec:external_critic}), which requires an output that depends on the current state alone, whereas an LSTM value function also depends on the trajectory history. We therefore train a variant whose value network is an MLP (Sec.~\ref{sec:implementation_details}), while the policy retains its LSTM, and carry out the ablation on it, so that both critics are compared on the same policy. The ablation is carried out on a single training run.

\begin{figure}[t]
    \centering
    \includegraphics[width=\columnwidth, trim={0 0 0 0.1cm}, clip]{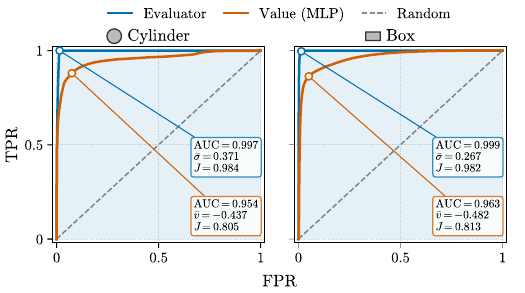}
    \caption{ROC curves of the evaluator and of the PPO value function (MLP) on the same held-out rollout data, from the training run of the ablation (Sec.~\ref{sec:ablation_value}). Markers indicate the operating points selected by Youden's $J$ statistic.}
    \label{fig:roc_comparison}
\end{figure}

\paragraph{ROC analysis}
We compare the discriminative ability of the evaluator and the MLP value function using ROC analysis on the same held-out rollout data (Sec.~\ref{sec:algorithm_tuning}). For each state in the held-out set, we compute both the evaluator score $\sigma = f(\boldsymbol{s})$ and the value estimate $v = V(\boldsymbol{s})$, and construct the respective ROC curves. Each model is assigned its own optimal threshold $\bar{\sigma} \in (0,1)$ and $\bar{v} \in \mathbb{R}$, respectively, via Youden's J statistic, and assessed via AUC. Fig.~\ref{fig:roc_comparison} reports the results of this comparison.

Both models separate successful from unsuccessful states well. The evaluator reaches an AUC of $0.997$ on the cylinder and $0.999$ on the box, against $0.954$ and $0.963$ for the value function. Taken alone, the ROC analysis would therefore suggest that the value function is a viable replacement.

\paragraph{End-to-end comparison}
We deploy both variants within the full pipeline, each with its own threshold. Table~\ref{tab:ablation_value} reports the SR and critic interventions per episode ($N_{\mathrm{int}}$, i.e., switches from \texttt{RL} to \texttt{PLAN} mode). One intervention is typically needed from an arbitrary initial configuration, or none if it already scores above the threshold; further ones typically indicate that the policy failed from the selected configuration. With the evaluator, the framework succeeds in $93.9\,\%$ and $94.9\,\%$ of the episodes on the cylinder and the box. With the value function, the success rate drops to $81.9\,\%$ on the box and to $5.2\,\%$ on the cylinder.

The value function thus performs worse than the evaluator on both tasks. We attribute this to its nature as a by-product of RL training: it is fitted on the states that the policy visits while exploring, which depend on the task and may not include the configurations queried by the sampler. The evaluator, instead, is designed for this role, and is trained on states drawn from a distribution chosen to cover these queries (Sec.~\ref{sec:external_critic}). This limitation does not emerge from the ROC analysis, which measures how well successful and failed states are separated, rather than whether the best-scoring candidate leads to success.

Finally, on the same training run, the full framework, with the LSTM value network, and its MLP-value variant achieve comparable success rates when both use the evaluator (Table~\ref{tab:ablation_value}), which supports carrying out the ablation on the MLP variant.

\begin{table}[t]
    \centering
    \footnotesize
    \caption{Full pipeline SR and critic interventions per episode ($N_{\mathrm{int}}$) over $4096$ episodes, on a single training run.}
    \label{tab:ablation_value}
    \setlength{\tabcolsep}{3pt}
    \begin{tabular}{@{}llcccc@{}}
        \toprule
        & & \multicolumn{2}{c}{\iconcyl\ Cylinder} & \multicolumn{2}{c}{\iconbox\ Box} \\
        \cmidrule(lr){3-4} \cmidrule(lr){5-6}
        Value net. & Critic & SR (\%) & $N_{\mathrm{int}}$ & SR (\%) & $N_{\mathrm{int}}$ \\
        \midrule
        \multicolumn{6}{@{}l}{\textit{Full framework}} \\
        LSTM & Evaluator & 94.0 & 1.10 & 94.5 & 0.94 \\
        \midrule[\heavyrulewidth]
        \multicolumn{6}{@{}l}{\textit{Ablation: evaluator vs value (same policy)}} \\
        MLP  & Evaluator & 93.9 & 0.88 & 94.9 & 1.03 \\
        MLP  & Value     & 5.2  & 6.47 & 81.9 & 1.23 \\
        \bottomrule
    \end{tabular}
\end{table}

\subsection{Real hardware experiments}
\label{sec:real_hardware_experiments}

We deploy the full framework on a physical KUKA LBR iiwa\,14 manipulator. The evaluator and the policy are queried at $25$\,Hz, joint position commands are sent to the robot at $250$\,Hz via the Fast Robot Interface (FRI), and the contact-free planner runs asynchronously at $2$\,Hz. Object pose is obtained from a Vicon motion capture system, whose update rate is well above the $25$\,Hz rate of the policy. Since the policy is trained on one side of the workspace, on the real robot we exploit the symmetry of the planar task with respect to the axis through the goal: when the object lies in the opposite half-plane, observations and actions are mirrored, so that a single policy pushes the object from both sides.

We perform 10 trials on the cylinder task, each starting from a different initial configuration of the robot and of the object. The framework succeeds in 9 of the 10 trials. In the failed trial, the object stopped outside the goal tolerance. A successful trial is shown in Fig.~\ref{fig:teaser_cyl}. We limit the quantitative real-world evaluation to the cylinder: a repeatable evaluation requires randomized initial object poses, which for the rotationally symmetric cylinder only involve its position, whereas for the box both position and orientation must be set by hand, which is considerably harder to do in a controlled and repeatable way without an automatic reset. A successful trial on the box is shown qualitatively in Fig.~\ref{fig:teaser_box}.

%
%

\section{Conclusion}
In this work we presented a hybrid reinforcement learning and planning framework for whole-body manipulation, designed to spend training effort on the contact-rich part of the task rather than on contact-free exploration. The policy is trained from a single nominal initial configuration, while an external critic decides at runtime whether it should act or the robot should first be repositioned by a motion planner. 
We showed that this approach makes training faster and more reliable: within the same training budget, the proposed policy reaches a $90\,\%$ success rate in all six training runs, three per task, against one of six for pure RL and none for OmniReset, and the full framework succeeds in about $94\,\%$ of the episodes from arbitrary initial configurations. The framework is also simple to implement: the policy needs only a sparse reward and the nominal configuration, the evaluator is a plain MLP trained by regression with a threshold selected by a standard statistical criterion, and the planner can be any collision-free one. An ablation on a single training run showed that the PPO value function cannot replace the evaluator, since it is unreliable on the configurations queried by the sampler.

The framework also has limitations.
The evaluator is tied to the policy, and must be retrained whenever the policy changes, although at a small cost.
Our grid-based planner suits the planar setting, but scales poorly with the number of joints, and would be replaced by a sampling-based planner on higher-dimensional systems.
Future work will extend the framework beyond whole-body pushing, towards other manipulation tasks that combine contact-free and contact-rich motions.

\appendices
\section{Implementation parameters}
\label{app:params}

Table~\ref{tab:exp_params} reports the parameters of the task, of the domain randomization, and of each module of the framework.
\begin{table}[!ht]
    \centering
    \caption{Implementation parameters.}
    \label{tab:exp_params}
    \footnotesize
    \setlength{\tabcolsep}{4pt}
    \begin{tabular}{@{}ll@{}}
        \toprule
        \multicolumn{2}{@{}l}{\textbf{Task \& termination}} \\
        \midrule
        Goal position / yaw (box) & $(-0.8,\, 0)$\,m / $-\pi/2$\,rad \\
        Goal tolerance, position / yaw (box) & $0.02$\,m / $0.1$\,rad \\
        Episode timeout (train / eval.) & $20$\,s / $30$\,s \\
        Object rest timeout (train / eval.) & $3$\,s / $15$\,s \\
        Object initial $x$ (eval.) & $\mathcal{U}(-0.8,\, -0.6)$\,m \\
        Object initial $y$ (eval.) & $\mathcal{U}(-0.7,\, -0.6)$\,m \\
        Object initial yaw (box, eval.) & $\mathcal{U}(-\pi/4,\, \pi/4)$\,rad \\
        Cylinder radius / height & $0.075$\,m / $0.3$\,m \\
        Box size & $0.2 \times 0.118 \times 0.3$\,m \\
        Joint limits (joints 2, 4, 6) & $\pm 0.95 \cdot 120^\circ$ \\
        Nominal configuration $\boldsymbol{q}_0$ & $(\pi/2,\, 0,\, 0)$\,rad \\
        Nominal criterion distance $d_{\max}$ & $0.22$\,m \\
        \midrule
        \multicolumn{2}{@{}l}{\textbf{Domain randomization (per step / per episode)}} \\
        \midrule
        Object mass & $\mathcal{U}(2,\, 10)$\,kg \\
        Static / dynamic friction & $\mathcal{U}(0.2,\, 0.7)$ / $\mathcal{U}(0.1,\, 0.6)$ \\
        Restitution & $\mathcal{U}(0,\, 0.05)$ \\
        Obs.\ noise std, object position & $2.5 \cdot 10^{-3}$ / $5 \cdot 10^{-3}$\,m \\
        Obs.\ noise std, object yaw (box) & $0.05$ / $0.05$\,rad \\
        Obs.\ noise std, joint position & $10^{-4}$ / $10^{-4}$\,rad \\
        \midrule
        \multicolumn{2}{@{}l}{\textbf{PPO-RNN}} \\
        \midrule
        Learning rate / action scale & $10^{-4}$ / $0.7$ \\
        Discount $\gamma_\text{RL}$ / GAE $\lambda$ & $0.995$ / $0.95$ \\
        Rollout length / mini-batches / epochs & $400$ / $8$ / $4$ \\
        Clip ratio (policy / value) & $0.15$ / $0.15$ \\
        Entropy coef.\ / value loss scale & $0.01$ / $2$ \\
        KL threshold / gradient norm clip & $0.016$ / $0.5$ \\
        Parallel environments / training budget & $4096$ / $3 \cdot 10^5$ steps \\
        Physics / policy rate & $250$ / $25$\,Hz \\
        Sparse reward gain $k$ & $5000$ \\
        \midrule
        \multicolumn{2}{@{}l}{\textbf{Evaluator}} \\
        \midrule
        Learning rate / batch size & $10^{-3}$ / $4096$ \\
        Weight decay / dropout & $10^{-5}$ / $0.1$ \\
        Max.\ epochs / early stopping patience & $100$ / $20$ \\
        Label discount $\gamma_e$ & $0.999$ \\
        Rollout episodes (nominal / arbitrary) & $5 \cdot 10^4$ ($20\%$ / $80\%$) \\
        Nominal perturbation std.\ $\delta_q$ & $0.25$\,rad \\
        States kept per episode & initial $+$ up to $20$\\
        Train / validation split (by episode) & $80\%$ / $20\%$ \\
        \midrule
        \multicolumn{2}{@{}l}{\textbf{Online planner \& runtime}} \\
        \midrule
        Grid resolution / A$^*$ weight & $25^3$ / $1.5$ \\
        Link radius / safety margin (sim. / real) & $0.06$ / $0.02$ / $0.03$\,m \\
        Follower $v_\text{max}$ / $a_\text{max}$ & $0.7$\,rad/s / $0.8$\,rad/s$^2$ \\
        Score threshold $\bar{\sigma}$, cylinder (per run) & $0.268$, $0.319$, $0.332$ \\
        Score threshold $\bar{\sigma}$, box (per run) & $0.214$, $0.237$, $0.285$ \\
        Planning check period $T_r$ & $0.5$\,s \\
        Object motion tolerance (pos. / yaw) & $0.02$\,m / $0.1$\,rad \\
        \bottomrule
    \end{tabular}
\end{table}
\printbibliography

@article{peterson1954theory,
  author  = {Peterson, W. Wesley and others},
  title   = {The Theory of Signal Detectability},
  journal = {IRE Trans. Inf. Theory},
  volume  = {4},
  number  = {4},
  pages   = {171--212},
  year    = {1954}
}

@article{youden1950index,
  author  = {Youden, William J.},
  title   = {Index for Rating Diagnostic Tests},
  journal = {Cancer},
  volume  = {3},
  number  = {1},
  pages   = {32--35},
  year    = {1950}
}

@phdthesis{Pohl1969,
  author = {Pohl, Ira},
  title  = {Bi-directional and Heuristic Search in Path Problems},
  school = {Stanford Univ.},
  year   = {1969}
}

@article{chi2025diffusion,
  author  = {Chi, Cheng and others},
  title   = {Diffusion policy: Visuomotor policy learning via action diffusion},
  journal = {Int. J. Robot. Res.},
  volume  = {44},
  number  = {10-11},
  pages   = {1684--1704},
  year    = {2025}
}

@article{billard2019trends,
  author  = {Billard, Aude and others},
  title   = {Trends and challenges in robot manipulation},
  journal = {Science},
  volume  = {364},
  number  = {6446},
  pages   = {eaat8414},
  year    = {2019}
}

@article{andrychowicz2020learning,
  author  = {Andrychowicz, Marcin and others},
  title   = {Learning dexterous in-hand manipulation},
  journal = {Int. J. Robot. Res.},
  volume  = {39},
  number  = {1},
  pages   = {3--20},
  year    = {2020}
}

@article{pang2023global,
  author  = {Pang, Tao and others},
  title   = {Global Planning for Contact-Rich Manipulation via Local Smoothing of Quasi-Dynamic Contact Models},
  journal = {IEEE Trans. Robot.},
  volume  = {39},
  number  = {6},
  pages   = {4691--4711},
  year    = {2023}
}

@inproceedings{leve2025scaling,
  author    = {Lev\'{e}, Victor and others},
  title     = {Scaling Whole-Body Multi-Contact Manipulation with Contact Optimization},
  booktitle = {Proc. IEEE-RAS Int. Conf. Humanoid Robots (Humanoids)},
  year      = {2025}
}

@inproceedings{bauza2025demostart,
  author    = {Bauza, Maria and others},
  title     = {{DemoStart}: Demonstration-led auto-curriculum applied to sim-to-real with multi-fingered robots},
  booktitle = {Proc. IEEE Int. Conf. Robot. Autom. (ICRA)},
  year      = {2025}
}

@inproceedings{leve2024explicit,
  author    = {Lev\'{e}, Victor and others},
  title     = {Explicit contact optimization in whole-body contact-rich manipulation},
  booktitle = {Proc. IEEE-RAS Int. Conf. Humanoid Robots (Humanoids)},
  pages     = {451--458},
  year      = {2024}
}

@article{suh2026contact,
  author  = {Suh, H. J. Terry and others},
  title   = {Dexterous contact-rich manipulation via the contact trust region},
  journal = {Int. J. Robot. Res.},
  year    = {2026}
}

@inproceedings{delaguila2023nonprehensile,
  author    = {{Del Aguila Ferrandis}, Juan and others},
  title     = {Nonprehensile Planar Manipulation through Reinforcement Learning with Multimodal Categorical Exploration},
  booktitle = {Proc. IEEE/RSJ Int. Conf. Intell. Robots Syst. (IROS)},
  year      = {2023}
}

@article{hochreiter1997long,
  author  = {Hochreiter, Sepp and others},
  title   = {Long Short-Term Memory},
  journal = {Neural Comput.},
  volume  = {9},
  number  = {8},
  pages   = {1735--1780},
  year    = {1997}
}

@article{schulman2017proximal,
  author  = {Schulman, John and others},
  title   = {Proximal policy optimization algorithms},
  journal = {arXiv:1707.06347},
  year    = {2017}
}

@article{posa2014direct,
  author  = {Posa, Michael and others},
  title   = {A direct method for trajectory optimization of rigid bodies through contact},
  journal = {Int. J. Robot. Res.},
  volume  = {33},
  number  = {1},
  pages   = {69--81},
  year    = {2014}
}

@article{hauser2011randomized,
  author  = {Hauser, Kris and others},
  title   = {Randomized multi-modal motion planning for a humanoid robot manipulation task},
  journal = {Int. J. Robot. Res.},
  volume  = {30},
  number  = {6},
  pages   = {678--698},
  year    = {2011}
}

@article{yin2026omnireset,
  author  = {Yin, Patrick and others},
  title   = {Emergent dexterity via diverse resets and large-scale reinforcement learning},
  journal = {arXiv:2603.15789},
  year    = {2026}
}

@article{barreiros2025learning,
  author  = {Barreiros, Jose A. and others},
  title   = {Learning contact-rich whole-body manipulation with example-guided reinforcement learning},
  journal = {Sci. Robot.},
  volume  = {10},
  number  = {105},
  pages   = {eads6790},
  year    = {2025}
}

@article{tang2023industreal,
  author  = {Tang, Bingjie and others},
  title   = {{IndustReal}: Transferring contact-rich assembly tasks from simulation to reality},
  journal = {arXiv:2305.17110},
  year    = {2023}
}

@inproceedings{yamada2021mopa,
  author    = {Yamada, Jun and others},
  title     = {Motion planner augmented reinforcement learning for robot manipulation in obstructed environments},
  booktitle = {Proc. Conf. Robot Learn. (CoRL)},
  pages     = {589--603},
  year      = {2021}
}

@inproceedings{zhou2025spire,
  author    = {Zhou, Zihan and others},
  title     = {{SPIRE}: Synergistic Planning, Imitation, and Reinforcement for Long-Horizon Manipulation},
  booktitle = {CoRL Workshop Learn. Effective Abstractions Planning},
  year      = {2025}
}

@article{mittal2025isaac,
  author  = {Mittal, Mayank and others},
  title   = {{Isaac Lab}: A {GPU}-accelerated simulation framework for multi-modal robot learning},
  journal = {arXiv:2511.04831},
  year    = {2025}
}

@inproceedings{konidaris2009skill,
  author    = {Konidaris, George and Barto, Andrew},
  title     = {Skill discovery in continuous reinforcement learning domains using skill chaining},
  booktitle = {Proc. Adv. Neural Inf. Process. Syst. (NeurIPS)},
  year      = {2009}
}

@inproceedings{bagaria2019option,
  author    = {Bagaria, Akhil and Konidaris, George},
  title     = {Option discovery using deep skill chaining},
  booktitle = {Proc. Int. Conf. Learn. Represent. (ICLR)},
  year      = {2020}
}

%

\end{document}